\documentclass[letterpaper,10pt,conference]{ieeeconf}
\IEEEoverridecommandlockouts
\useRomanappendicesfalse

\usepackage{graphicx}
\usepackage{amsmath,amssymb}
\usepackage{booktabs,multirow}
\usepackage{algorithm}
\usepackage[noend]{algpseudocode}
\usepackage{xcolor}
\usepackage{cite}
\usepackage{url}
\usepackage{placeins}
\usepackage{tikz}
\usetikzlibrary{arrows.meta,calc,shapes.geometric}
\definecolor{ckvBlue}{HTML}{2E6DB4}
\definecolor{ckvBlueLight}{HTML}{D7E4F4}
\definecolor{ckvCompute}{HTML}{E6E9EE}
\definecolor{ckvComputeDark}{HTML}{CBD3DE}
\definecolor{ckvGray}{HTML}{9A9A9A}
\usepackage[hidelinks]{hyperref}

\newcommand{\method}{CadenceKV}

\newcounter{obs}

\title{\LARGE\bfseries
CadenceKV: Efficient Long-Horizon Robotic World Modeling\\
via Predictive KV Cache Offloading}

\author{Yangming Zhang$^{*}$, Siyi Wu$^{*}$, Yuanbin Man, Miao Yin$^{\dagger}$
\\Department of Computer Science and Engineering, University of Texas at Arlington\\
{\tt\small \{yangming.zhang, siyi.wu, yuanbin.man, miao.yin\}@uta.edu}
\thanks{$^{*}$Yangming~Zhang is the leading co-first author, while Siyi~Wu is the secondary co-first author.\quad
  $^{\dagger}$Miao~Yin is the corresponding author.}
}

\begin{document}
\bstctlcite{cadenceIEEEcontrol}
\maketitle
\thispagestyle{empty}
\pagestyle{empty}
\suppressfloats[t]

\begin{abstract}
Robotic world models support planning by predicting how a scene will change as a robot acts. A longer attention window lets the model use earlier observations to keep its predictions consistent over time. It also requires a larger key-value (KV) cache. Offloading older KV states to host memory saves GPU memory, but fetching them only after each layer computes its attention query can stall generation.

We introduce \method{}, a training-free framework for predictive KV offloading in autoregressive video diffusion. Its multi-timescale predictor uses attention scores from the preceding chunk to prefetch relevant history. Within the current chunk, it predicts each layer's query from an earlier activation and the target layer's own conditioning. Existing query-aware selectors can thus identify changes in demand before the target query is available. The model reuses the refined selection across denoising steps, giving a deadline-aware scheduler multiple opportunities to incorporate newly retrieved KV states without blocking generation.

On 34\,s MiniWorld rollouts from held-out DROID episodes, \method{} achieves a $1.90\times$ speedup over long-window inference. In the final 17\,s, it improves three-view PSNR against recorded observations by 0.28\,dB over the short window. On RoboTwin~2.0, \method{} reduces LingBot-VA's peak GPU history KV memory by 64\% with similar task success.
\end{abstract}
\section{Introduction}
\label{sec:intro}
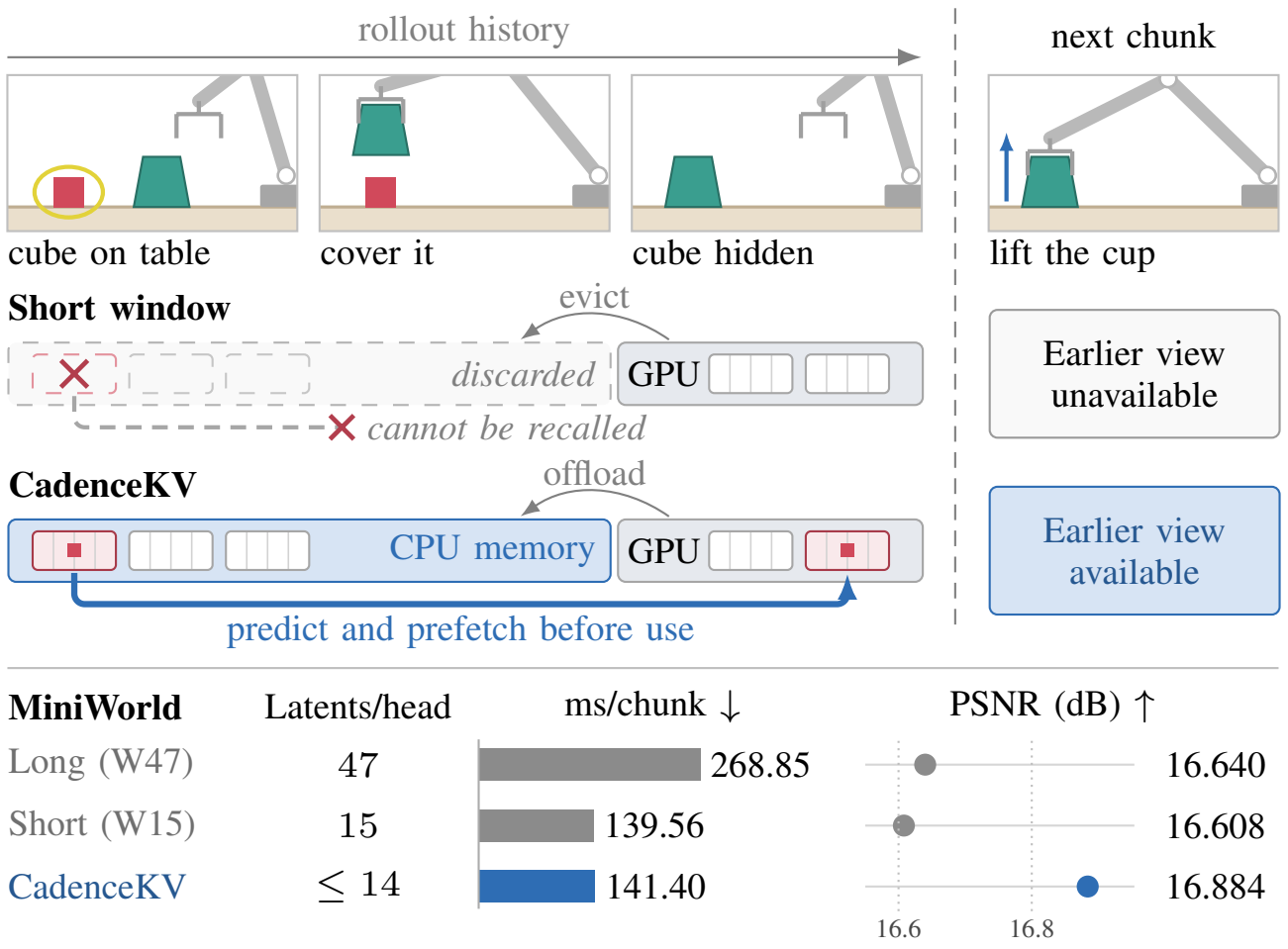
\begin{figure}[t]
  \centering
  \resizebox{\linewidth}{!}{
\begin{tikzpicture}[x=1cm,y=1cm,font=\scriptsize,
    rowtitle/.style={anchor=north west,inner sep=0pt},
    region/.style={minimum height=0.42cm,inner sep=0pt,anchor=west,rounded corners=1.5pt},
    tile/.style={draw=gray!70,fill=white,rounded corners=1pt,minimum width=0.56cm,minimum height=0.26cm,inner sep=0pt,
      path picture={\foreach \i in {1,2,3}
        \draw[gray!35,line width=0.3pt] ($(path picture bounding box.south west)!\i/4!(path picture bounding box.south east)$) -- ++(0,0.3);}},
    keytile/.style={tile,draw=ckvCube!80!black,fill=ckvCube!12},
    ghost/.style={draw=gray!45,dashed,fill=none,rounded corners=1pt,minimum width=0.56cm,minimum height=0.26cm,inner sep=0pt},
    glyph/.style={fill=ckvCube,inner sep=0pt,minimum size=0.09cm},
  ]
  \definecolor{ckvCube}{HTML}{D1495B}
  \definecolor{ckvCup}{HTML}{3A9E8F}
  \definecolor{ckvTable}{HTML}{EADFCC}
  \definecolor{ckvTableEdge}{HTML}{BFAE92}
  \def\fw{1.95}\def\fh{1.05}
  \def\zs{1.25}\def\zx{0.22}\def\zy{-0.24}
  \def\ckvScene#1#2#3#4#5#6#7{%
    \begin{scope}[shift={(#1,#2)}]
    \begin{scope}
    \clip (0,0) rectangle (\fw,-\fh);
    \begin{scope}[scale=\zs,shift={(-\zx,-\zy)}]
      \fill[white] (0,0) rectangle (1.95,-1.3);
      \fill[ckvTable] (0,-0.95) rectangle (1.95,-1.3);
      \draw[ckvTableEdge,line width=0.6pt] (0,-0.95) -- (1.95,-0.95);
      \ifnum#7=1 \fill[ckvCube] (0.47,-0.95) rectangle (0.63,-0.79);\fi
      \filldraw[fill=ckvCup,draw=ckvCup!70!black,line width=0.4pt]
        (#5-0.15,#6) -- (#5+0.15,#6) -- (#5+0.1,#6+0.27) -- (#5-0.1,#6+0.27) -- cycle;
      \coordinate (S) at (1.72,-0.78);
      \coordinate (G) at (#3,#4);
      \coordinate (E) at ($(S)!0.5!(G)+(0.05,0.42)$);
      \draw[gray!55,line width=2.6pt,line cap=round,line join=round] (S) -- (E) -- (G);
      \fill[gray!70,rounded corners=0.5pt] (1.58,-0.95) rectangle (1.86,-0.83);
      \foreach \p in {S,E} \filldraw[fill=white,draw=gray!60,line width=0.5pt] (\p) circle (0.045);
      \draw[gray!75,line width=0.8pt]
        (G) -- ++(0,-0.07) (#3-0.12,#4-0.07) -- (#3+0.12,#4-0.07)
        (#3-0.12,#4-0.07) -- ++(0,-0.13) (#3+0.12,#4-0.07) -- ++(0,-0.13);
    \end{scope}
    \end{scope}
    \draw[gray!50] (0,0) rectangle (\fw,-\fh);
    \end{scope}}
  \def\cubeHighlight#1#2{\draw[yellow!85!black,thick] (#1+0.4125,#2-0.7875) ellipse (0.23 and 0.17);}

  \draw[-{Latex[length=1.6mm]},gray] (0,0.12) -- (6.15,0.12);
  \node[anchor=south,gray,inner sep=1pt] at (3.075,0.14) {rollout history};
  \node[anchor=south,inner sep=1pt] at (7.575,0.14) {next chunk};
  \draw[densely dashed,gray] (6.375,0.45) -- (6.375,-3.71);

  \ckvScene{0}{0}{1.25}{-0.38}{1.05}{-0.95}{1}
  \ckvScene{2.1}{0}{0.55}{-0.30}{0.55}{-0.67}{1}
  \ckvScene{4.2}{0}{1.25}{-0.38}{0.55}{-0.95}{0}
  \ckvScene{6.6}{0}{0.55}{-0.58}{0.55}{-0.95}{0}
  \cubeHighlight{0}{0}
  \foreach \x/\lab in {0/cube on table,2.1/cover it,4.2/cube hidden,6.6/lift the cup}
    \node[anchor=north west,inner sep=0pt] at (\x,-\fh-0.05) {\lab};
  \draw[-{Latex[length=1.3mm]},ckvBlue,thick] (6.72,-0.85) -- (6.72,-0.38);

  \def\yb{-2.01}
  \node[rowtitle] at (0,-1.47) {\textbf{Short window}};
  \node[region,draw=gray!60,dashed,fill=gray!5,minimum width=4.05cm] at (0,\yb) {};
  \node[ghost,draw=ckvCube!60] at (0.45,\yb) {};
  \node[ghost] at (1.1,\yb) {};
  \node[ghost] at (1.75,\yb) {};
  \draw[ckvCube!85!black,line width=0.9pt] (0.36,\yb-0.09) -- (0.54,\yb+0.09) (0.36,\yb+0.09) -- (0.54,\yb-0.09);
  \node[anchor=east,inner sep=1pt,text=gray] at (4.0,\yb) {\textit{discarded}};
  \node[region,draw=gray!70,fill=ckvCompute,minimum width=2.05cm] at (4.1,\yb) {};
  \node[anchor=west,inner sep=1pt] at (4.13,\yb) {GPU};
  \node[tile] at (5.0,\yb) {};
  \node[tile] at (5.65,\yb) {};
  \draw[-{Latex[length=1.3mm]},gray] (4.45,\yb+0.23) to[bend right=35] node[above,inner sep=1pt] {evict} (3.45,\yb+0.23);
  \draw[gray!70,densely dashed,line width=0.8pt,rounded corners=2pt] (0.45,\yb-0.15) -- (0.45,\yb-0.36) -- (2.25,\yb-0.36);
  \draw[ckvCube!85!black,line width=0.9pt] (2.25,\yb-0.36) ++(-0.08,-0.08) -- ++(0.16,0.16) ++(0,-0.16) -- ++(-0.16,0.16);
  \node[anchor=west,text=gray,inner sep=1pt] at (2.38,\yb-0.36) {\textit{cannot be recalled}};
  \node[draw=ckvGray,rounded corners=1.5pt,anchor=west,minimum width=1.95cm,minimum height=.86cm,
        align=center,fill=gray!5] at (6.6,\yb) {Earlier view\\unavailable};
  \def\yb{-3.2}
  \node[rowtitle] at (0,-2.66) {\textbf{\method{}}};
  \node[region,draw=ckvBlue,fill=ckvBlueLight,minimum width=4.05cm] at (0,\yb) {};
  \node[keytile] (key) at (0.45,\yb) {};
  \node[glyph] at (key) {};
  \node[tile] at (1.1,\yb) {};
  \node[tile] at (1.75,\yb) {};
  \node[anchor=east,inner sep=1pt,text=ckvBlue] at (4.0,\yb) {CPU memory};
  \node[region,draw=gray!70,fill=ckvCompute,minimum width=2.05cm] at (4.1,\yb) {};
  \node[anchor=west,inner sep=1pt] at (4.13,\yb) {GPU};
  \node[tile] at (5.0,\yb) {};
  \node[keytile] (back) at (5.65,\yb) {};
  \node[glyph] at (back) {};
  \draw[-{Latex[length=1.3mm]},gray] (4.45,\yb+0.23) to[bend right=35] node[above,inner sep=1pt] {offload} (3.45,\yb+0.23);
  \draw[ckvBlue,very thick,-{Latex[length=1.8mm]},rounded corners=2pt]
    (0.45,\yb-0.15) -- (0.45,\yb-0.36) -- node[below,inner sep=1.5pt,text=ckvBlue] {predict and prefetch before use}
    (5.65,\yb-0.36) -- (5.65,\yb-0.15);
  \node[draw=ckvBlue,rounded corners=1.5pt,anchor=west,minimum width=1.95cm,minimum height=.86cm,
        align=center,fill=ckvBlueLight,text=ckvBlue!80!black] at (6.6,\yb) {Earlier view\\available};

  \draw[gray!50] (0,-3.99) -- (8.55,-3.99);
  \node[anchor=west,inner sep=0pt,font=\scriptsize\bfseries] at (0,-4.25) {MiniWorld};
  \node[inner sep=0pt] at (2.36,-4.25) {Latents/head};
  \node[inner sep=0pt] at (4.34,-4.25) {ms/chunk $\downarrow$};
  \node[inner sep=0pt] at (7.03,-4.25) {PSNR (dB) $\uparrow$};
  \foreach \name/\y/\budget/\ms/\quality/\tone in {
     Long (W47)/-4.64/47/268.85/16.640/ckvGray!90!black,
     Short (W15)/-5.05/15/139.56/16.608/ckvGray!90!black,
     \method{}/-5.46/{\leq 14}/141.40/16.884/ckvBlue}{
    \node[anchor=west,inner sep=0pt,text=\tone!80!black] at (0,\y) {\name};
    \node[inner sep=0pt] at (2.36,\y) {$\budget$};
    \fill[\tone] (3.17,\y-.107) rectangle ++({.00555*\ms},.214);
    \node[anchor=west,inner sep=1.7pt] at ({3.17+.00555*\ms},\y) {\ms};
    \draw[gray!32] (5.77,\y) -- (7.58,\y);
    \fill[\tone] ({5.77+(\quality-16.55)*4.48},\y) circle (.074);
    \node[anchor=west,inner sep=0pt] at (7.78,\y) {\quality};
  }
  \draw[gray!65] (3.17,-4.47) -- (3.17,-5.61);
  \foreach \v in {16.6,16.8}{
    \draw[gray!50,densely dotted] ({5.77+(\v-16.55)*4.48},-4.48) -- ++(0,-1.16)
      node[below,inner sep=1pt,font=\tiny,text=black!72] {\v};
  }
\end{tikzpicture}}
  \caption{\textbf{Predictive retrieval of earlier observations.}
  Top, a robot lifts a cup. Each block represents the KV of an earlier chunk. The blue arrow traces the retrieval of the last unobstructed view of the cube. Bottom, MiniWorld on 56 DROID rollouts of 34\,s. With \method{}, each head reads at most 14 of the 47 historical latents. PSNR compares all three views with recorded observations during the final 17\,s.}
  \label{fig:teaser}
\end{figure}

Robotic world models predict the consequences of actions for planning and decision-making~\cite{guo2026ctrlworld,gao2026dreamdojo}.
Autoregressive video diffusion models generate these predictions one chunk of frames at a time, repeatedly attending to earlier observations as they denoise each chunk~\cite{huang2025selfforcing,gao2026dreamdojo}.
Consider a robot lifting a cup that has covered a cube for several seconds (Fig.~\ref{fig:teaser}). Recent frames show the gripper's motion, while an earlier view reveals where the cube will reappear.

A rolling window bounds memory and computation by discarding older key-value (KV) states~\cite{huang2025selfforcing}. In doing so, it can discard the last unobstructed view of the cube.
Hand-crafted rules for retrieving such views often generalize poorly across manipulation tasks~\cite{shah2026halo}.
A more scalable approach is to let the model learn which past observations matter for each prediction. MemLearner shows that the diffusion loss alone provides sufficient supervision for this choice in video world models~\cite{yu2026memlearner}.
At inference, query-aware selectors use the model's learned queries and keys to rank historical KV states~\cite{cai2026focusedforcing,zhao2026omnimem}.

Selecting a small subset limits how much history each layer reads. The model still needs access to a growing KV cache because an observation ignored for many steps can become relevant again. Offloading older states to host memory saves GPU memory, but waiting for each layer's query to fetch them can stall attention.
\textbf{Can robotic world models draw on a longer history without increasing generation latency?}

Our key insight is that attention demand is predictable at multiple timescales. Consecutive chunks often attend to the same observations, giving an early estimate of what to retrieve. Activations from the current chunk reveal changes in demand before the target layer runs. Repeated denoising gives that layer several opportunities to use the retrieved history.

We introduce \textbf{\method{}}, a training-free framework for predictive KV offloading in long-horizon robotic world models.
\method{} prefetches history across chunks and refines the selection within each chunk. Since the target layer's adaptive layer normalization (AdaLN) parameters are known in advance, we can apply its conditioned query transformation to an earlier activation. Query-aware selectors use the predicted query to rank history. A deadline-aware scheduler progressively incorporates ready KV states as the model reuses this ranking across denoising steps.

On 34\,s rollouts from held-out DROID episodes~\cite{khazatsky2024droid}, \method{} preserves MiniWorld's long-window prediction quality at 47\% lower latency per chunk (Fig.~\ref{fig:teaser}).
Across three query-aware selectors, \method{} roughly halves GPU KV storage. When we hold the scoring frequency fixed, offloading changes latency by less than 1\,ms per chunk for each selector.
These memory savings extend to closed-loop manipulation. On RoboTwin~2.0~\cite{chen2025robotwin}, LingBot-VA~\cite{li2026lingbotva} with \method{} uses a 64\% smaller GPU history cache and achieves a success rate comparable to the original policy's.

Our contributions are as follows.
\begin{itemize}
    \item \textbf{Temporal structure of KV demand.} We formulate adaptive history retrieval as a deadline-constrained prediction problem. We show that demand becomes more predictable within a chunk and persists across denoising steps, allowing late transfers to improve generation.
    \item \textbf{Multi-timescale attention demand prediction.} We introduce a training-free predictor that combines cross-chunk prefetching, AdaLN-aware cross-layer prediction, and cross-step selection reuse. It enables existing query-aware selectors to identify relevant KV states ahead of attention.
    \item \textbf{Deadline-aware progressive KV refinement.} We design a scheduler that adapts KV transfers to the bandwidth and computation time available before each attention read. It incorporates ready replacements at the earliest feasible denoising step without waiting for the entire selection.
\end{itemize}
\section{Related Work}
\label{sec:related}

\subsection{Long-Horizon Robotic World Models}
\label{sec:related_wm}
Robotic world models predict the consequences of actions~\cite{gao2026dreamdojo,zhao2026miniworld} and support closed-loop control~\cite{li2026lingbotva}.
When occlusions outlast a rolling window~\cite{huang2025selfforcing,yang2026longlive}, earlier views can be recovered using robot poses or scene geometry~\cite{guo2026ctrlworld,zheng2026memworld,xiao2025worldmem}.
WorldKV retrieves archived KV chunks using camera poses, actions, or the current denoising query~\cite{yi2026worldkv}.
MemLearner trains query tokens to extract relevant information from past frames~\cite{yu2026memlearner}.
\method{} predicts each layer's KV demand from the pretrained model's own activations, allowing retrieval to begin before the layer computes its query. This requires no additional training or task-specific retrieval rules.

\subsection{Adaptive History Selection and KV Cache Management}
\label{sec:related_memory}
Cache policies compress video history~\cite{samuel2026fastar,ji2026forcingkv,wu2026worldtrace}, allocate per-head read budgets~\cite{tan2026scoutcache}, or selectively refresh visual tokens across robot decisions~\cite{ding2026wamcache}.
Future Forcing estimates future query distributions to guide eviction and merging~\cite{luo2026futureforcing}.

OmniMem reloads selected blocks before attention~\cite{zhao2026omnimem}. Quest ranks KV pages~\cite{tang2024quest} and Focused Forcing ranks historical frames~\cite{cai2026focusedforcing} using the current query.
\method{} leaves the ranking to the selector and predicts which entries to bring to the GPU. Entries skipped for many chunks remain available in host memory when the robot revisits an object.

\subsection{Predictive KV Offloading and Scheduling}
\label{sec:related_efficiency}
InfiniGen predicts next-layer demand from the current layer's input in language models~\cite{lee2024infinigen}, and FreeKV corrects speculative retrieval per head~\cite{liu2026freekv}.
In video world models, WorldPager prefetches from extrapolated camera poses~\cite{liu2026worldpager}, while DraftKV combines geometric retrieval with query-based scoring and streams KV tiles during attention~\cite{zhou2026draftkv}.

In block diffusion language models, HERALD refines speculative candidates using the next block's actual queries and reuses the resulting subset across denoising steps~\cite{kwon2026herald}.
\method{} applies the target layer's own AdaLN modulation to an earlier hidden state. This lets each layer refine cross-chunk prefetches before its query is available and use late arrivals during denoising.
\section{Key Insights}
\label{sec:insights}

\begin{figure*}[t]
  \centering
  \resizebox{\textwidth}{!}{\input{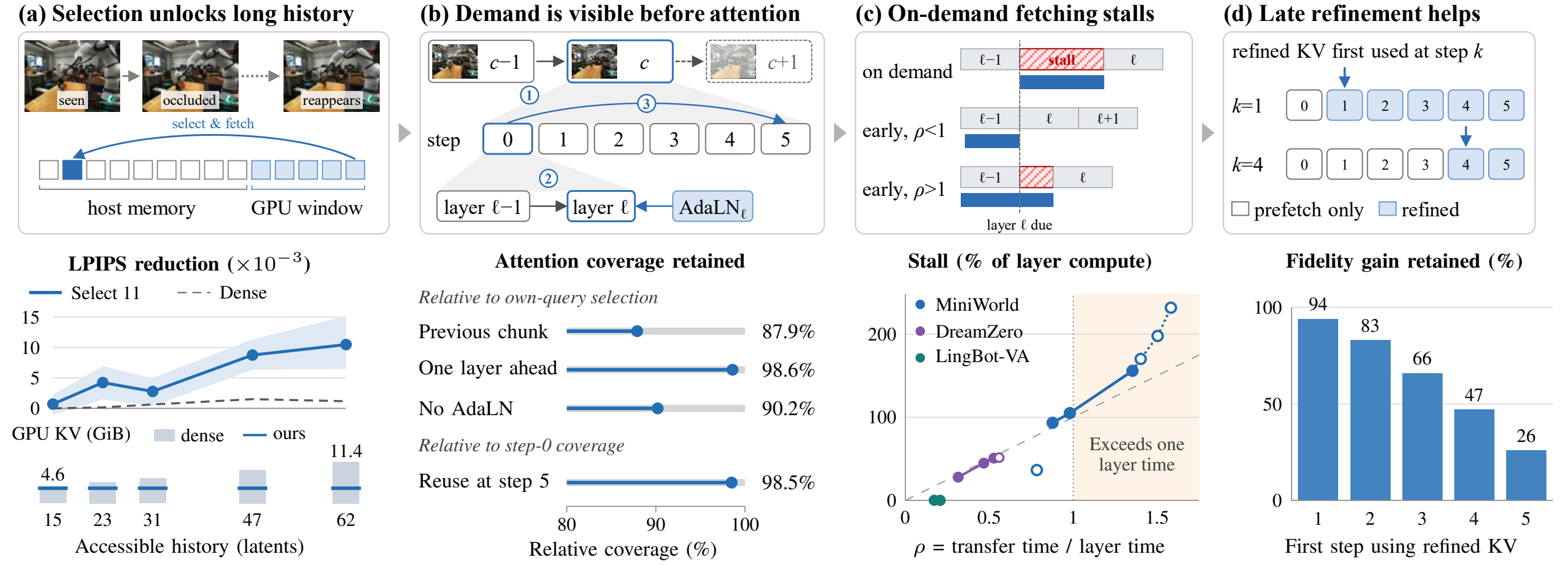}}
  \caption{\textbf{How much history to store, what to predict, and when to retrieve it.}
  Top, schematics of history access. Bottom, measurements.
  (a)~LPIPS reduction against recorded observations relative to W15 (shading gives the paired 95\% interval), and GPU KV storage.
  (b)~Attention coverage relative to the target query for chunk and layer prediction, and relative to the initial coverage for step reuse.
  (c)~On-demand stalls as a fraction of layer compute time. Open markers indicate competing transfers.
  (d)~Fraction of the PSNR gain over prefetching retained when refinement starts after step~0. We measure PSNR against the long-window output and normalize the gain to 100\% for refinement at step~0.}
  \label{fig:insights}
\end{figure*}

\subsection{Adaptive History Selection Requires Scalable KV Storage}
\label{sec:insight_history}

A short window limits both how far back a model can look and how much history it reads. We vary the accessible history from 15 to 62 latents while selecting at most 11 older latents per head. We denote a dense window of $n$ latents by W$n$.

On 16 held-out DROID clips, a longer candidate history improves prediction quality over seconds 17--34 (Fig.~\ref{fig:insights}(a)). At 62 latents, selection reduces LPIPS against recorded observations by 0.0105 relative to W15, compared with 0.0012 for dense attention. Keeping all KV on the GPU raises storage from 4.61 to 11.44\,GiB. With offloading, GPU KV storage stays at 4.18\,GiB across all five history lengths.

\noindent\textbf{Insight 1. A fixed attention budget can benefit from a growing history.} Storing older KV on the host lets the model choose from more observations without enlarging its active GPU cache.

\subsection{Attention Demand Is Predictable Across Timescales}
\label{sec:insight_prediction}

The preceding chunk's scores allow retrieval to start early but can miss changes in viewpoint or action. On MiniWorld, they retain 87.9\% of the attention coverage obtained with the target layer's own query (Fig.~\ref{fig:insights}(b)).

An earlier layer's activation already reflects the current chunk. The target layer's AdaLN scale and shift are known in advance~\cite{peebles2023dit}. Applying its conditioned query transformation to the preceding layer's input raises relative coverage to 98.6\%. This more accurate prediction leaves less time for transfer, but demand persists across denoising steps. At step~5, the initial selection retains 98.5\% of its step-0 coverage.

\noindent\textbf{Insight 2. Multi-timescale prediction reconciles lead time and accuracy.} Cross-chunk prefetching leaves only missed entries for cross-layer refinement. Cross-step reuse gives those entries more time to arrive.

\subsection{Retrieval Costs Require Adaptive Scheduling}
\label{sec:insight_deadline}
\label{sec:insight_scheduling}

\begin{figure}[t]
  \centering
  \includegraphics[width=\columnwidth]{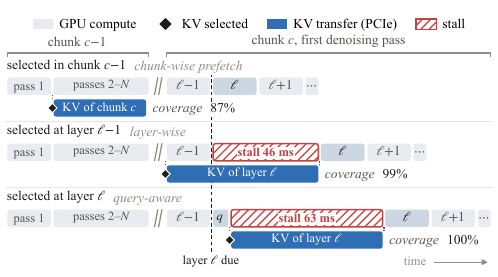}
  \caption{\textbf{Fresher information selects KV more accurately but leaves less time to move it.}
  When the KV of layer $\ell$ in chunk $c$ is selected and transferred (not to scale).
  Selected at layer $\ell{-}1$ or $\ell$, it is still in flight when layer $\ell$ is due, and the GPU stalls.
  Coverage is relative to selecting with layer $\ell$'s own query. MiniWorld on H100.}
  \label{fig:timeline}
\end{figure}

Using an activation closer to the target layer improves prediction but leaves less time to move KV (Appendix~\ref{sec:supp_execution}, Fig.~\ref{fig:timeline}). Figure~\ref{fig:insights}(c) plots on-demand stalls against the ratio $\rho$ of transfer time to layer compute time across three models. When $\rho>1$, a transfer started one layer ahead can still be in flight when attention begins.

How much does a missed deadline cost? On MiniWorld, we vary when each layer first uses the refined selection. Starting at step~1 leaves five of six steps to use the new KV and retains 94\% of the fidelity gain from immediate refinement over prefetching alone. Starting at step~3 retains 66\%, and even the final step alone retains 26\% (Fig.~\ref{fig:insights}(d)).

\noindent\textbf{Insight 3. Each denoising step offers another retrieval deadline.} Earlier updates benefit more reads, so each layer should use refined history as soon as it is ready.
\begin{figure}[t]
  \centering
  \includegraphics[page=2,width=\columnwidth,trim=0 26pt 0 2pt,clip]{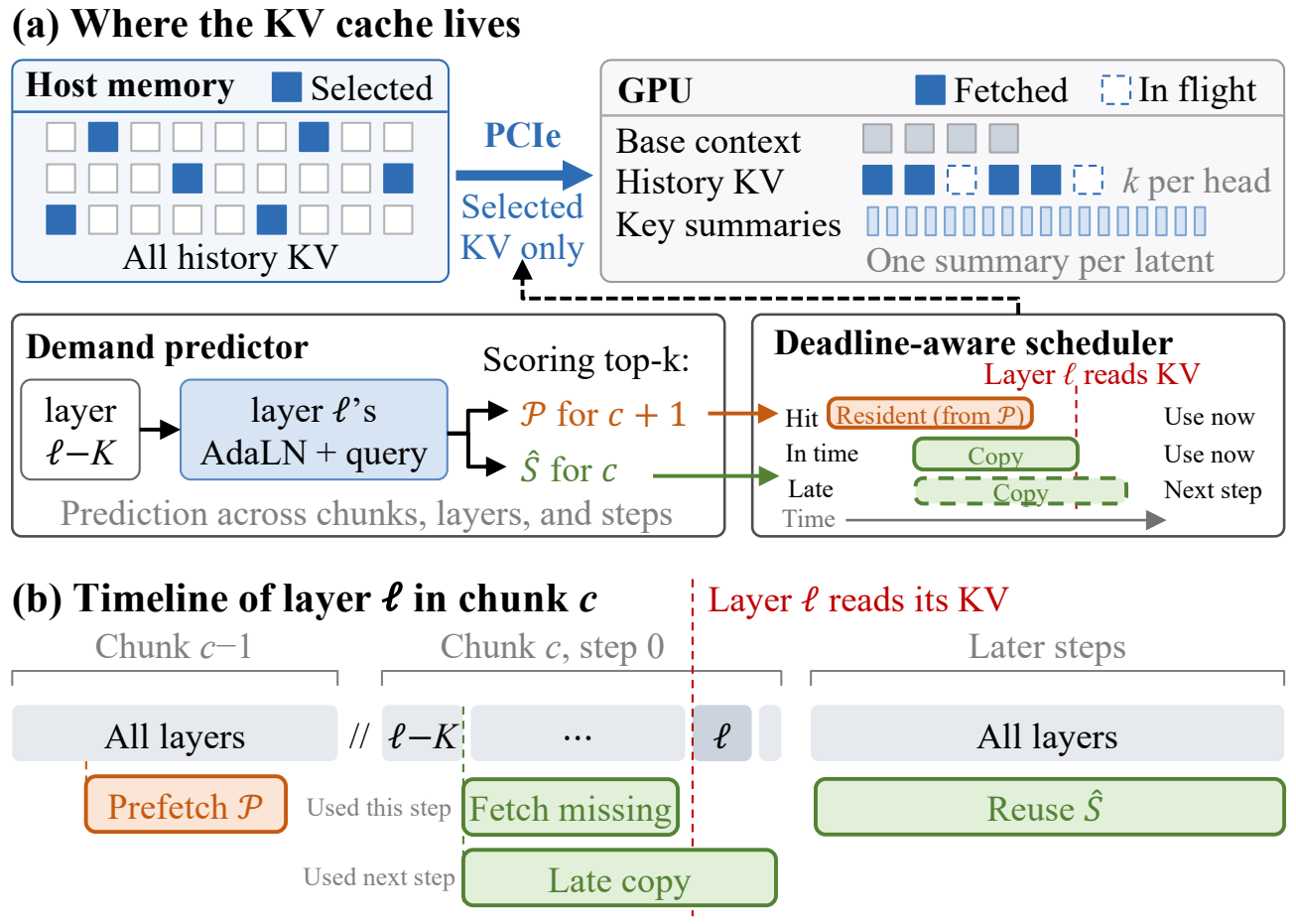}
  \caption{\textbf{Multi-timescale prediction and deadline-aware KV retrieval.}
  (a)~The GPU holds the active context and key summaries. In the History KV row, solid blue squares mark entries ready for attention and dashed squares mark transfers still in flight from host memory.
  (b)~Scores from chunk $c-1$ determine the prefetch set $\mathcal P$. The predictor combines the input to layer $\ell-K$ with layer $\ell$'s AdaLN conditioning to obtain the refined target $\widehat{\mathcal S}$. The layer reuses this target across denoising steps. If a replacement misses the read deadline (red line), layer $\ell$ keeps the prefetched entry for this read and can use the replacement at a later step.}
  \label{fig:overview}
\end{figure}
\section{CadenceKV}
\label{sec:method}

\method{} combines multi-timescale attention demand prediction with deadline-aware KV retrieval (Fig.~\ref{fig:overview}). The predictor estimates which history each layer will need, first from the preceding chunk and then from the current chunk's activations. The scheduler decides when each retrieved entry can join the active context as denoising proceeds.

\subsection{Deadline-Constrained History Retrieval}
\label{sec:method_problem}
\label{sec:problem}

Given past observations and planned actions, a robotic world model generates chunk $c$ in $S$ denoising steps. Each step $s$ gives layer $\ell$ a new deadline $d_{cs\ell}$ for retrieving history. This is the time attention would begin if all requested KV were already on the GPU. If a transfer misses this deadline, the layer proceeds with its current context and can use the new entry at a later step in the same chunk.

Suppose one schedule replaces latent $i$ with $j$ at step~1 and another makes the same replacement at step~3. Both transfer the same bytes and end with the same cache. Only the reads at steps~1 and~2 differ. On a fixed trajectory, the earlier replacement improves coverage if the head assigns more attention mass to $j$ than to $i$ over those two reads.

\paragraph{Working set and readiness}
Each entry holds the KV states of all spatial tokens in one latent for layer $\ell$ and head $h$. Let $\mathcal R_{c\ell h}(t)$ denote the GPU-resident entries at time $t$. The working set $\mathcal W$ combines a fixed base $\mathcal B_c$ with an active set $\mathcal A$ drawn from older history $\mathcal H_c$. Only entries ready before the read can join $\mathcal A$,
\begin{equation}
  \begin{aligned}
    \mathcal W_{cs\ell h}&=\mathcal B_c\cup\mathcal A_{cs\ell h},\qquad
                              |\mathcal A_{cs\ell h}|\le k,\\
    \mathcal A_{cs\ell h}&\subseteq\mathcal H_c\cap\mathcal R_{c\ell h}(d_{cs\ell}^{-}).
  \end{aligned}
  \label{eq:method_working_set}
\end{equation}
The base context $\mathcal B_c$ contains the attention sink and the most recently completed chunk.

We choose the per-head limit $k$ to fit the GPU budget $M$ after reserving space for the base context, the current chunk, key summaries, and staging buffers.

\paragraph{Cumulative attention coverage}
On a fixed reference trajectory, let $u^\star_{cs\ell hi}$ denote head $h$'s full-history attention mass on latent $i$, summed over query positions. Our objective sums the mass covered across all reads subject to Eq.~\eqref{eq:method_working_set},
\begin{equation}
  \max_{\mathcal A}\;
    \sum_{s=0}^{S-1}\sum_{\ell,h}
       \sum_{i\in\mathcal A_{cs\ell h}} u^\star_{cs\ell hi},
  \quad M_{\rm KV}(t)\leq M\ \forall t,
  \label{eq:problem_objective}
\end{equation}
where $M_{\rm KV}(t)$ includes KV storage, summaries, and staging buffers.
Since future attention weights are unknown, we predict which entries matter and schedule their retrieval to benefit as many reads as possible.

\subsection{Multi-Timescale Attention Demand Prediction}
\label{sec:method_prediction}

Predicting demand a chunk ahead allows transfers to start early, but a change in viewpoint or action can make that prediction stale. We use current activations to refine it and reuse the resulting selection across denoising steps.

\paragraph{Cross-chunk prefetching}
While generating chunk $c-1$, we use its attention scores to rank the history eligible for chunk $c$. The top $k$ latents per head form the prefetch set $\mathcal P_{c\ell h}$. Retrieval can thus begin before any activation of chunk $c$ is available.

\paragraph{AdaLN-aware cross-layer prediction}
We know the AdaLN scale and shift for layer $\ell$ before its input arrives. We take the earlier hidden state $\mathbf X_{c0a}$ before layer $a$ applies its modulation, then apply layer $\ell$'s own conditioned query transformation $\mathcal T_{c0\ell}$. This gives the step-0 query estimate
\begin{equation}
  \widehat{\mathbf Q}_{c\ell}^{(K)}
    =\mathcal T_{c0\ell}(\mathbf X_{c0a}),\qquad a=\max(0,\ell-K).
  \label{eq:method_predicted_query}
\end{equation}
Changing the lookahead $K$ changes only the source activation. The target layer supplies the normalization, AdaLN scale and shift, query projection, query normalization, and positional encoding.

For each head, a query-aware selector scores completed non-sink latents using the predicted query and compact key summaries $\overline{\mathbf K}$. Ranking the eligible candidates for each chunk gives the refined target $\widehat{\mathcal S}$ and the next prefetch set $\mathcal P$,
\begin{equation}
  \begin{aligned}
    \widehat{\boldsymbol u}_{c\ell h}
       &=\operatorname{Score}(\widehat{\mathbf Q}_{c\ell h}^{(K)},\overline{\mathbf K}_{c\ell h}),\\
    \widehat{\mathcal S}_{c\ell h}
       &=\operatorname{TopK}_{i\in\mathcal H_c}(\widehat u_{c\ell hi},k),\\
    \mathcal P_{c+1,\ell h}
       &=\operatorname{TopK}_{i\in\mathcal H_{c+1}}(\widehat u_{c\ell hi},k).
  \end{aligned}
  \label{eq:method_score}
\end{equation}
Chunk $c-1$ belongs to $\mathcal B_c$ and becomes eligible for prefetch when chunk $c$ replaces it in $\mathcal B_{c+1}$.
The scheduler needs only candidate IDs and scores. These can come from our default row-mean keys and sampled queries, Quest's query-dependent bounds~\cite{tang2024quest}, or our adaptation of Focused Forcing~\cite{cai2026focusedforcing}.

\paragraph{Cross-step selection reuse}
The target $\widehat{\mathcal S}_{c\ell h}$ predicted at step~0 remains useful across denoising steps (Sec.~\ref{sec:insight_prediction}). Reusing it lets later steps benefit from newly arrived KV without repeating the prediction. For selectors that require exact reranking at each step, the prediction guides prefetching and any residual misses must be fetched before attention.

\subsection{Deadline-Aware Progressive KV Refinement}
\label{sec:method_scheduling}

The predicted target can remain fixed while the active context changes. At each attention read, the scheduler admits the highest-priority replacements that are ready and leaves the remaining slots unchanged (Algorithm~\ref{alg:cadencekv}).

\paragraph{Progressive context refinement}
\method{} lets each layer incorporate part of its target at each denoising step (Fig.~\ref{fig:overview}(b)).
For a fixed chunk, layer, and head, let $\mathcal A_{-1}$ contain the ready entries of $\mathcal P$. At step $s$, let $U_s^+$ be the admitted additions and $U_s^-$ the entries they replace. The active selection becomes
\begin{equation}
  \mathcal A_s=(\mathcal A_{s-1}\setminus U_s^-)\cup U_s^+,
  \qquad |\mathcal A_s|\leq k.
  \label{eq:method_context_update}
\end{equation}
For example, a layer whose replacements are ready at step~1 can already use them while another layer keeps its prefetched entries until step~2.

\paragraph{Importance-aware KV replacement}
Given the active set $\mathcal A$ and target $\widehat{\mathcal S}$, we consider additions in $\widehat{\mathcal S}\setminus\mathcal A$ in descending score order.
We fill free slots first, then pair each addition with the lowest-scoring unpaired entry in $\mathcal A\setminus\widehat{\mathcal S}$.
Each swap has a nonnegative predicted gain $\widehat u_{i_{\rm in}}-\widehat u_{i_{\rm out}}\geq 0$ under the fixed ranking, although actual attention weights can change across steps.
The scheduler tracks residency per head and requests a PCIe transfer only if an entry is absent and no copy is in flight.

\begin{algorithm}[t]
    \caption{\method{} for one generation chunk}
    \label{alg:cadencekv}
    \small
    \begin{algorithmic}[1]
        \Require Prefetched sets $\mathcal P_c$, key summaries $\overline{\mathbf K}$, budget $k$ per head, lookahead $K$
        \State Initialize each active set with its ready prefetched entries.
        \Statex \textit{When a layer's step-0 source activation is available}
        \State Predict the query using Eq.~\eqref{eq:method_predicted_query}.
        \State Score history to obtain $\widehat{\mathcal S}_c$ and $\mathcal P_{c+1}$ (Eq.~\eqref{eq:method_score}).
        \State Pair additions with free slots or the lowest-ranked entries outside $\widehat{\mathcal S}_c$.
        \State Reuse resident KV and pending copies.
        \State Schedule the remaining copies by score and earliest feasible deadline (Eq.~\eqref{eq:method_deadline}).
        \State Prefetch $\mathcal P_{c+1}$ for the next chunk.
        \Statex \textit{Before each layer's attention at denoising step $s$}
        \For{each pending update due by step $s$}
            \If{the data are resident and the slots are safe to reuse}
                \State Apply Eq.~\eqref{eq:method_context_update} and retire the update.
            \EndIf
        \EndFor
        \State Run attention with the active set. Carry unfinished updates to the next step, if any.
        \Statex \textit{After denoising}
        \State Archive the completed chunk and update key summaries.
    \end{algorithmic}
\end{algorithm}

\paragraph{Transfer-aware lookahead calibration}
Predicting earlier can extend the transfer window at the cost of less accurate queries. For backends that expose activations layer by layer, we calibrate $K$ offline for each model, GPU, and budget. We choose the smallest lookahead whose nominal compute window covers 99.9\% of profiled residual copy times,
\begin{equation}
  K^\star=\min\{K\in\mathcal K\mid\widehat F(K\bar T)\geq0.999\}.
  \label{eq:method_lookahead}
\end{equation}
Here $\mathcal K$ contains the supported lookaheads, $\widehat F$ is the empirical distribution function of residual copy times, and $\bar T$ is the mean layer compute time.
If none qualifies, we use $\max\mathcal K$. When a backend batches predictions, $K$ controls the source activation alone. In both cases, the scheduler uses the time left when the request is issued.

\paragraph{Deadline-aware admission}
Earlier refinements can benefit more denoising steps (Fig.~\ref{fig:insights}(d)). The scheduler considers reads in deadline order and assigns to each read the highest-priority replacements that fit the remaining transfer time and staging space.
For a proposed batch $U$, the transfer volume is $V(U)=\sum_h n_h(U)b_{\ell h}$, where $n_h(U)$ counts new host requests for head $h$ and $b_{\ell h}$ is the KV size of one entry.
Given issue time $t_0$, we estimate the completion time and the earliest feasible step as
\begin{equation}
  \begin{aligned}
    \widehat f(U)&=t_0+T_{\rm queue}(U)
      +\frac{V(U)}{\widehat B_{\rm eff}}+\widehat T_{\rm local}(U),\\
    s^\star(U)&=\min\{s\in\{0,\ldots,S-1\}\mid\widehat f(U)\leq d_{cs\ell}\}.
  \end{aligned}
  \label{eq:method_deadline}
\end{equation}
$T_{\rm queue}$ accounts for earlier transfers, including pending copies needed by $U$. We profile the effective bandwidth $\widehat B_{\rm eff}$ and local issue and gather costs $\widehat T_{\rm local}$ on the target hardware. If the feasible set is empty, we take $s^\star(U)=\infty$.

\textbf{Estimated completion times guide transfer planning, while actual readiness governs admission.}
At each read, the scheduler applies Eq.~\eqref{eq:method_context_update} only to updates whose data are resident and whose slots are safe to reuse. Unfinished updates remain eligible at later reads of the same chunk.

\begin{table*}[t]
  \centering
  \caption{\textbf{Long-horizon prediction and generation at short-window KV budgets.}
  (a)~MiniWorld over seconds 17--34, averaged over three views and 56 DROID episodes.
  (b)~Quality is external-view PSNR/FVD on MiniWorld and VBench-Long on Self Forcing. Fidelity to the original model is external-view PSNR on MiniWorld, teacher-forced error on Self Forcing, and PSNR/error on LingBot. PSNR is in dB.}
  \label{tab:main}
  \footnotesize
  \setlength{\tabcolsep}{3pt}
  \begin{tabular*}{\textwidth}{@{\extracolsep{\fill}}lcccccc@{}}
    \toprule
    \multicolumn{2}{@{}l}{\textbf{(a) MiniWorld, 34\,s rollouts}} &
    \multicolumn{3}{c}{Recorded observations} & \multicolumn{2}{c}{W47 output}\\
    \cmidrule(lr){3-5}\cmidrule(l){6-7}
    Method & ms/chunk $\downarrow$ & PSNR $\uparrow$ & LPIPS $\downarrow$ & SSIM $\uparrow$ & PSNR $\uparrow$ & LPIPS $\downarrow$\\
    \midrule
    Original (W47) & 268.85 & 16.640 & 0.3231 & 0.6694 & ref. & ref.\\
    Short window (W15) & 139.56 & 16.608 & 0.3249 & 0.6649 & 21.708 & 0.1491\\
    Shared prefetch & 144.09 & \textbf{16.904} & \textbf{0.3130} & 0.6775 & 22.309 & 0.1357\\
    \midrule
    Per-head prefetch & 139.57 & 16.766 & 0.3168 & 0.6707 & 22.076 & 0.1398\\
    $+$ Refinement (\method{}) & 141.40 & 16.884 & 0.3136 & \textbf{0.6784} & \textbf{22.711} & \textbf{0.1269}\\
    \bottomrule
  \end{tabular*}
  \par\smallskip
  \begin{tabular*}{\textwidth}{@{\extracolsep{\fill}}llcccccc@{}}
    \toprule
    \textbf{(b) Model} & Method & GPU (GB) & Host (GB) & Latency (ms) & Speedup & Quality & Fidelity \\
    \midrule
        \multirow{4}{*}{\shortstack[l]{MiniWorld\\(10\,s)}} & Original (W47) & 9.67 & -- & 156.8 & 1.00$\times$ & 22.38 / 47.8 & ref. \\
        & Short window (W15) & 5.05 & -- & 127.1 & 1.23$\times$ & 22.31 / 48.5 & 31.32 \\
        & WorldKV-style & 5.50 & 6.6 & 126.1 & 1.24$\times$ & 22.33 / 47.4 & 31.94 \\
        & \method{} & 4.99 & 6.6 & 129.0 & 1.22$\times$ & 22.38 / 47.5 & \textbf{37.57} \\
        \midrule
        \multirow{3}{*}{\shortstack[l]{Self Forcing\\(30\,s)}} & Original (W21) & 5.87 & -- & 786.7 & 1.00$\times$ & 78.97 & ref. \\
        & Short window (W12) & 3.46 & -- & 595.9 & 1.32$\times$ & 79.16 & 0.320 \\
        & \method{} & 3.84 & 5.6 & 656.7 & 1.20$\times$ & 79.12 & \textbf{0.250} \\
        \midrule
        \multirow{4}{*}{\shortstack[l]{LingBot-World-Fast\\(33 latents)}} & Original (global) & 81.2 & -- & 4431 & 1.00$\times$ & -- & ref. \\
        & Short window (W12) & 55.2 & -- & 3288 & 1.35$\times$ & -- & 14.72 / 0.285 \\
        & WorldKV-style & 55.9 & 40.8 & 3279 & 1.35$\times$ & -- & 14.78 / 0.285 \\
        & \method{} & 55.9 & 40.8 & 3388 & 1.31$\times$ & -- & \textbf{15.24} / \textbf{0.266} \\
    \bottomrule
  \end{tabular*}
\end{table*}

\subsection{Implementation and Applicability}
\label{sec:method_implementation}
\label{sec:method_applicability}

\method{} requires neither retraining nor changes to the attention operator. The runtime tracks resident and pending IDs per head, gathers local entries on the GPU, and batches missing KV into asynchronous host-to-device copies.
Layer-wise backends pool requests by within-head rank, breaking ties by head index. Batched backends admit resident hits and allocate a shared per-layer copy budget by descending selector score.

Cross-layer prediction applies when the target modulation is available in advance and activations are sufficiently stable across layers. Cross-chunk prefetching and cross-step reuse can be enabled independently.
At full budget, preserving the original KV order reproduces the GPU-resident output bit for bit on MiniWorld, Self Forcing, and LingBot-World-Fast.
The GPU allocates fixed capacity for active history KV and staging buffers. Key summaries and the host archive grow with history. Appendix~\ref{sec:supp_execution} details the scoring rules and execution schedules.

\section{Experiments}
\label{sec:experiments}

\subsection{Experimental Setup}
\label{sec:exp_setup}

\paragraph{Models and data}
We adapt MiniWorld~\cite{zhao2026miniworld}, a 1B-parameter action-conditioned world model, to two external cameras and one wrist camera. Following Ctrl-World~\cite{guo2026ctrlworld}, we evaluate it on held-out DROID~\cite{khazatsky2024droid} episodes (256 clips of 10\,s and 56 of 34\,s).
For text-to-video generation, we test Self Forcing~\cite{huang2025selfforcing} (Wan2.1-T2V-1.3B~\cite{wan2025wan}) on 128 MovieGen prompts~\cite{polyak2024moviegen}. For camera control, we test LingBot-World-Fast~\cite{robbyant2026lingbotworld} (18.5B) on 64 image-trajectory pairs combining VBench-I2V~\cite{huang2025vbenchpp} images with 12 camera trajectories at 480P.

\paragraph{Baselines and budgets}
We compare against the original GPU-resident model and a short window of recent latents. On MiniWorld, each head keeps the sink, the two newest latents, and up to 11 of the remaining 44 in W47. This gives at most 14 latents per head, one fewer than W15. Self Forcing and LingBot use the same protected context and three optional latents per head as W12.
Our WorldKV-style baseline~\cite{yi2026worldkv} ranks history at the same budget using wrist-camera poses on MiniWorld and camera trajectories on LingBot.

\paragraph{Prediction and retrieval}
On H100, Self Forcing and LingBot issue transfers one layer ahead during step~0 ($K=1$). MiniWorld predicts from the preceding layer's saved input in a batch and first incorporates refinements at step~1. Appendix~\ref{sec:supp_execution} gives the corresponding transfer windows.

\paragraph{Metrics}
We distinguish \emph{prediction quality} against recorded DROID observations from \emph{fidelity} to the original model's output.
We measure the former with PSNR, LPIPS~\cite{zhang2018lpips}, SSIM, and FVD~\cite{unterthiner2018fvd}, and evaluate text-to-video quality with VBench-Long~\cite{huang2025vbenchpp}.
Fidelity is video PSNR or LPIPS against the original generation, or the relative $\ell_2$ error in $x_0$ under teacher forcing with identical history and noise.
We compute 95\% bootstrap intervals over paired inputs. For temporal comparisons, we resample episodes after computing the change in gain within each one. Generation timings use a single H100.

\subsection{Long-Horizon Robotic World Modeling}
\label{sec:exp_main}
\label{sec:exp_long}

\paragraph{Beyond the training horizon}
On 56 DROID rollouts of 34\,s, \method{} takes 141.40\,ms per chunk compared with 139.56\,ms for W15, achieving a $1.90\times$ speedup over W47 (Table~\ref{tab:main}(a)).
During the final 17\,s, \method{} improves PSNR against recorded observations by 0.276\,dB over W15 (95\% CI $[0.191,0.363]$) and 0.245\,dB over W47. LPIPS falls by 0.0114 and 0.0096, respectively.

\paragraph{Refinement improves late-rollout prediction quality}
We hold per-head prefetching, inputs, and noise fixed. During the final 17\,s, refinement improves PSNR against recordings in 43 of 56 rollouts, LPIPS in 41, and SSIM in 54. The wrist view gains 0.217\,dB, compared with 0.046 and 0.092\,dB for the two external views. The mean PSNR gain at 17--34\,s is 0.118\,dB (95\% CI $[0.063,0.174]$), exceeding the gain at 4--10\,s by 0.110\,dB (paired 95\% CI $[0.055,0.165]$).

Refinement also improves fidelity to W47 by 0.635\,dB in the final interval. Reusing the retrieved entries in subsequent chunks cuts prefetch traffic from 724 to 198\,MB per chunk. Including 436\,MB of refinement transfers, total traffic falls by 12.4\% while latency increases by 1.83\,ms per chunk.

\paragraph{Shared and per-head selection}
Sharing a single prefetch set across heads gives a $1.87\times$ speedup and uses 41\% less GPU memory than W47. Compared with shared prefetching, \method{} achieves similar PSNR against recordings and improves fidelity to W47 by 0.402\,dB (95\% CI $[0.195,0.615]$).

\paragraph{Within the training horizon}
On 10\,s clips, \method{} matches W47's PSNR against the recorded external view (22.38\,dB) using 4.99\,GB of GPU memory. Latency is within 1.5\% of W15 (Table~\ref{tab:main}(b)).
Fidelity to W47 reaches 37.57\,dB, compared with 31.32\,dB for W15 and 31.94\,dB for pose-based retrieval (see also Appendix~\ref{sec:supp_retrieval}).

\subsection{Effectiveness of Predictive Offloading}
\label{sec:exp_ablation}
\label{sec:exp_prediction}

\paragraph{Fetching history ahead of attention}
On MiniWorld, \method{} reduces host-to-GPU traffic from 735 to 400\,MB per chunk and latency from 166.3 to 138.4\,ms compared with on-demand retrieval (Table~\ref{tab:ablation}). This matches the latency of the GPU-resident selector and comes within 0.33\,dB of its fidelity.
We average the median latency of the last five chunks over 31 clips. The on-demand baseline replays transfers, includes the measured scoring cost per chunk, and excludes planning overhead.

\begin{table}[t]
\centering\footnotesize
\setlength{\tabcolsep}{2.5pt}
\caption{\textbf{Component ablation} on MiniWorld (H100, mean-key, 25\% budget). Latency and host-to-device KV traffic are per chunk. PSNR measures fidelity to W47 over three views and 60 clips. Parentheses give paired changes from full \method{}. $^{\ast}$This row reuses the full configuration's latency and traffic.}
\label{tab:ablation}
\begin{tabular}{@{}lrrr@{}}
\toprule
Configuration & Lat.\ (ms) & PCIe (MB) & PSNR (dB) \\
\midrule
\method{} & 138.4 & 400 & 34.85 \\
$-$ correction (prefetch only) & 137.8 & 463 & 33.53 ($-$1.33) \\
$-$ AdaLN in predictor & 138.4$^\ast$ & 400$^\ast$ & 33.18 ($-$1.67) \\
$-$ per-head sets & 138.5 & 416 & 34.47 ($-$0.38) \\
$-$ deferral & 139.1 & 400 & 34.87 ($+$0.02) \\
Own-query on-demand fetch & 166.3 & 735 & 35.18 ($+$0.33) \\
\midrule
\textit{All KV on GPU} & \textit{138.4} & \textit{0} & \textit{35.18 ($+$0.33)} \\
\bottomrule
\end{tabular}
\end{table}

\begin{figure}[t]
  \centering
  \includegraphics[width=\columnwidth]{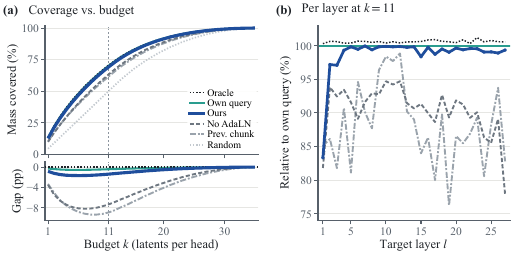}
  \caption{\textbf{Effectiveness of AdaLN-aware attention demand prediction.} (a)~Attention mass coverage and its gap to the exact-attention oracle across per-head selection budgets. (b)~Layer-wise coverage normalized to the target layer's own-query selection at $k=11$. \method{} closely approaches own-query selection across budgets and most layers, while removing AdaLN modulation or reusing previous-chunk scores reduces coverage.}
  \label{fig:pred_coverage}
\end{figure}

\paragraph{Cross-chunk and cross-layer prediction}
At $k{=}11$, the preceding chunk's scores cover 61.9\% of candidate attention mass. Predicting one layer ahead raises coverage to 69.4\%, close to 70.4\% with the actual query (Fig.~\ref{fig:pred_coverage}). Even 12 layers ahead, coverage reaches 65.1\%.

Holding the earlier activation and target query projection fixed, we obtain 63.5\% coverage without modulation and 68.0\% with the preceding layer's modulation in an InfiniGen-style predictor~\cite{lee2024infinigen}. Applying the target layer's AdaLN instead improves coverage by 1.37 percentage points at the same lookahead.

\paragraph{Fidelity of predicted queries}
We separate two sources of error on a single MiniWorld view. An oracle ranks latents by exact attention mass. A second selector uses the target layer's actual query with the same compact key summaries as \method{}. Relative to one-layer-ahead prediction, the oracle improves PSNR by 0.66\,dB, but using the actual query improves it by only 0.15\,dB. Omitting AdaLN costs 1.47\,dB on this view.

On 16 Self Forcing prompts, reusing the preceding layer's selection gives a teacher-forced error of 0.2701. Applying the target layer's query transformation to that same earlier input reduces the error to 0.2471, close to 0.2461 with the actual query. For predicted versus actual queries, the paired 95\% intervals include zero for both the PSNR gap on MiniWorld and the error gap on Self Forcing.

\paragraph{Refining the prefetched history}
On 60 clips, refinement improves mean PSNR to W47 by 1.33\,dB over per-head prefetching (95\% CI $[1.10,1.56]$). Removing AdaLN from the predictor costs 1.67\,dB, and sharing one selection across heads costs 0.38\,dB (Table~\ref{tab:ablation}).
Across all 256 clips, the deployed runtime improves three-view fidelity over the same per-head baseline by 1.44\,dB (95\% CI $[1.32,1.56]$) over frames 65--152.

\begin{figure}[t]
  \centering
  \includegraphics[width=\columnwidth]{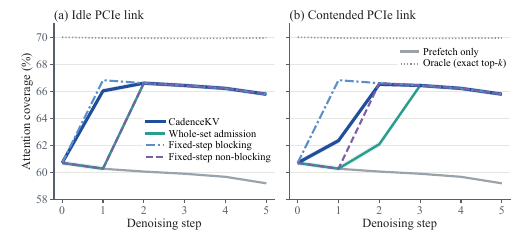}
  \caption{\textbf{Effectiveness of deadline-aware progressive refinement.} Attention coverage across denoising steps on MiniWorld (H100, mean-key, 25\% budget) under (a)~idle and (b)~contended PCIe conditions (18.6\,GB/s competing transfers). Progressive admission enables earlier use of refined history than whole-set admission, particularly under bandwidth contention. Admission policies are evaluated by replaying measured transfer completion times over 30 clips. Shaded regions denote 95\% intervals.}
  \label{fig:coverage_steps}
\end{figure}

\paragraph{Admitting refinements across denoising steps}
On the 34\,s rollouts, the scheduler assigns an average of 18.5 of 28 layers to step~1 and 9.5 to step~2. To isolate the effect of timing, we replay measured transfer completions with two policies. Progressive admission updates each layer as its refinement arrives. Whole-set admission waits for all layers.

Across 60 clips, 88.0\% of layers can use refinements at step~1 on an idle link. Under contention, 34.9\% can still do so, while whole-set admission delays 65.8\% of chunks until step~3. This flexibility improves fidelity to W47 by 0.09\,dB on the idle link and 0.16\,dB under contention.

To measure how much history each read retains (Eq.~\eqref{eq:problem_objective}), Fig.~\ref{fig:coverage_steps} reports the fraction of candidate attention mass covered on the 30 clips shared by all policies. Over steps~1--5, progressive admission improves mean coverage over whole-set admission by 1.15 percentage points on the idle link and 1.30 under contention.

\paragraph{Deferring late transfers}
In the deployed runtime, deferral saves 0.8\,ms per chunk over blocking refinement on an idle link and 3.0\,ms with 16.8\,GB/s of competing traffic. Fidelity differs by 0.02\,dB (Table~\ref{tab:ablation}).

\subsection{Closed-Loop Robot Manipulation}
\label{sec:exp_closed_loop}

We evaluate LingBot-VA~\cite{li2026lingbotva} on four RoboTwin~2.0 tasks~\cite{chen2025robotwin} using the released policy's seen-instruction protocol. Each configuration runs the same 25 expert-validated seeds per task, for 500 closed-loop trials in total.

\begin{table}[t]
  \caption{\textbf{Closed-loop manipulation on RoboTwin~2.0.}
  Task rows give successes out of 25 trials. W42 and W26 match the GPU history budgets of \method{} at $k=17$ and $k=8$. Mean decision times are grouped by GPU.}
  \label{tab:closed_loop}
  \centering
  \footnotesize
  \setlength{\tabcolsep}{2pt}
  \begin{tabular*}{\columnwidth}{@{\extracolsep{\fill}}lccccc@{}}
    \toprule
    & \multirow{2}{*}{Original} & \multicolumn{2}{c}{Short window} & \multicolumn{2}{c}{\method{}} \\
    \cmidrule(lr){3-4}\cmidrule(l){5-6}
    Task & & W42 & W26 & $k{=}17$ & $k{=}8$ \\
    \midrule
    Blocks ranking (RGB) & 25 & 25 & 25 & 25 & 25 \\
    Stack bowls (three) & 18 & 19 & 18 & 20 & 21 \\
    Put bottles in dustbin & 21 & 22 & 21 & 21 & 21 \\
    Open microwave & 11 & 12 & 11 & 10 & 10 \\
    \midrule
    Success rate & 75\% & 78\% & 75\% & 76\% & 77\% \\
    Peak KV (GiB) & 6.72 & 3.92 & 2.43 & 3.92 & 2.44 \\
    Decision (s), Ada & 4.15 & 3.97 & 3.82 & 3.35 & 3.27 \\
    Decision (s), H100 & 4.28 & 3.99 & -- & 3.24 & 3.18 \\
    \bottomrule
  \end{tabular*}
\end{table}

At $k=8$, \method{} reduces peak GPU history KV by 64\% and completes 77 of 100 episodes, compared with 75 for the original policy (Table~\ref{tab:closed_loop}).
Mean decision time falls from 4.15 to 3.27\,s on Ada and from 4.28 to 3.18\,s on H100 relative to the released runtime.
Success rates remain within two percentage points of the short windows at both matched cache sizes ($k=8$ vs.\ W26, $+2$ points, 95\% CI $[-10,+14]$).

\subsection{Generalization Across Models and Selectors}
\label{sec:exp_plugin}

\paragraph{Text- and camera-conditioned generation}
On Self Forcing, \method{} reduces teacher-forced error by 21.9\% over W12, improving 127 of 128 prompts (Table~\ref{tab:main}(b)). VBench-Long scores are similar across all three configurations.
On LingBot-World-Fast, \method{} improves fidelity by 0.52\,dB over W12 and reduces teacher-forced error by 6.8\%. On monotone camera trajectories, pose retrieval often selects the most recent chunk, reproducing W12's output on 57 of 64 inputs.
\method{} extends generation from 33 to 120 latents on one H100, using 58.5\,GB of GPU memory at 3.43\,s per chunk.

\begin{table}[t]
  \caption{\textbf{Selector compatibility on MiniWorld.}
  GPU KV is in GiB, latency in ms per chunk, and PSNR to W47 in dB for the first external, wrist, and second external views. GPU$^\ast$ ranks every forward pass. All other rows rank once per chunk.}
  \label{tab:plugin}
  \centering
  \footnotesize
  \setlength{\tabcolsep}{2pt}
  \begin{tabular*}{\columnwidth}{@{\extracolsep{\fill}}llrrc@{}}
    \toprule
    Selector & Access & KV & Lat. & PSNR to W47 \\
    \midrule
    \multirow{4}{*}{Mean-key}
      & GPU$^\ast$ & 8.94 & 149.6 & 36.60 / 31.81 / 36.41 \\
      & GPU & 8.94 & 140.2 & 36.98 / 31.84 / 36.72 \\
      & On demand & 2.31 & 166.6 & 36.98 / 31.84 / 36.72 \\
      & \method{} & 4.18 & \textbf{139.9} & 36.39 / 31.57 / 36.64 \\
    \midrule
    \multirow{4}{*}{Quest}
      & GPU$^\ast$ & 8.94 & 154.0 & 37.22 / 32.86 / 36.85 \\
      & GPU & 8.94 & 140.7 & 37.54 / 33.00 / 37.16 \\
      & On demand & 2.31 & 159.1 & 37.54 / 33.00 / 37.16 \\
      & \method{} & 4.18 & \textbf{139.9} & 37.08 / 32.82 / 36.90 \\
    \midrule
    \multirow{4}{*}{\shortstack[l]{Focused\\Forcing}}
      & GPU$^\ast$ & 8.94 & 158.3 & 36.41 / 31.69 / 36.07 \\
      & GPU & 8.94 & 141.3 & 36.63 / 31.91 / 36.26 \\
      & On demand & 2.31 & 160.8 & 36.63 / 31.91 / 36.26 \\
      & \method{} & 4.18 & \textbf{141.1} & 36.41 / 31.69 / 36.28 \\
    \bottomrule
  \end{tabular*}
\end{table}

\paragraph{Selector compatibility}
On 60 clips at $k=11$, refinement from step~1 improves mean three-view PSNR to W47 over each selector's prefetch-only baseline by 1.34\,dB for mean-key, 1.22\,dB for Quest~\cite{tang2024quest}, and 0.95\,dB for our adaptation of Focused Forcing~\cite{cai2026focusedforcing}.

For each selector, cross-step reuse differs from per-step GPU reranking by at most 0.08\,dB in the three-view mean and 0.24\,dB per view (Table~\ref{tab:plugin}). Appendix~\ref{sec:supp_retrieval} covers exact reranking with OmniMem~\cite{zhao2026omnimem}.

We average the last five chunks of 31 clips, adding measured scoring costs to in-place GPU attention and replaying on-demand transfers. At matched ranking frequency, \textbf{\method{} cuts GPU KV storage by 53\%} (8.94 to 4.18\,GiB) while staying within 1\,ms per chunk of GPU-resident selection. On-demand retrieval takes 14--19\% longer.

\begin{table}[t]
    \caption{\textbf{Effect of the history budget on Self Forcing.} We measure latency on H100 and fidelity on 128 prompts.
    Error is the relative $\ell_2$ error in $x_0$ under teacher forcing with W21 as the reference.}
    \label{tab:budget}
    \centering
    \footnotesize
    \setlength{\tabcolsep}{2pt}
    \begin{tabular*}{\columnwidth}{@{\extracolsep{\fill}}llrrr@{}}
        \toprule
        Budget & Method & GPU (GB) & ms / block & Error$\downarrow$ \\
        \midrule
        100\% & Original (W21) & 5.87 & 787.4 & ref. \\
        \midrule
        \multirow{3}{*}{10\%} & Short window & 2.93 & 552.3 & 0.363 \\
        & Prefetch only & 3.31 & 571.3 & 0.322 \\
        & \method{} & 3.31 & 585.2 & \textbf{0.314} \\
        \midrule
        \multirow{3}{*}{25\%} & Short window & 3.46 & 598.9 & 0.320 \\
        & Prefetch only & 3.84 & 628.6 & 0.272 \\
        & \method{} & 3.84 & 661.2 & \textbf{0.250} \\
        \midrule
        \multirow{3}{*}{50\%} & Short window & 4.27 & 660.3 & 0.266 \\
        & Prefetch only & 4.64 & 702.3 & 0.209 \\
        & \method{} & 4.65 & 745.1 & \textbf{0.181} \\
        \bottomrule
    \end{tabular*}
\end{table}

\paragraph{Fidelity at matched latency}
On Self Forcing, \method{} at a 25\% budget matches the latency of a 50\% short window (661.2 vs.\ 660.3\,ms per block), reduces teacher-forced error by 6.0\%, and saves 0.43\,GB (Table~\ref{tab:budget}). At 10\%, it also outperforms the 25\% window in both error and latency.

At equal budgets of 10\%, 25\%, and 50\%, \method{} reduces error relative to the short window by 13.6\%, 21.9\%, and 32.0\%. Refinement accounts for a growing share of this improvement. At 10\%, it reduces the error of prefetching alone by 0.008. At 50\%, the reduction grows to 0.028 with just 0.01\,GB of additional GPU memory.

\begin{table}[t]
    \centering
    \caption{\textbf{Prediction and admission timing across models.}
    We vary the prediction lookahead (top), then hold it at one layer and delay the first use of the refined history (bottom). Step~0 retains 100\% of the error reduction over prefetching alone.}
    \label{tab:timing_generalization}
    \footnotesize
    \setlength{\tabcolsep}{2pt}
    \begin{tabular*}{\columnwidth}{@{\extracolsep{\fill}}lrrr@{}}
        \toprule
        & Self Forcing & LongLive & LingBot-World-Fast \\
        \midrule
        \multicolumn{4}{@{}l}{\textit{Teacher-forced error} $\downarrow$} \\
        Previous chunk & 0.2707 & 0.2005 & 0.2784 \\
        12 layers ahead & 0.2514 & 0.1944 & 0.2727 \\
        \textbf{One layer ahead} & 0.2471 & 0.1864 & 0.2671 \\
        Actual query & 0.2461 & 0.1840 & 0.2656 \\
        \midrule
        \multicolumn{4}{@{}l}{\textit{Refinement gain retained} $\uparrow$} \\
        Step 1 & 57\% & 76\% & 92\% \\
        Step 2 & 23\% & 44\% & 31\% \\
        Step 3 & 9\% & 20\% & 10\% \\
        \bottomrule
    \end{tabular*}
\end{table}

\paragraph{Sensitivity to refinement timing}
We vary prediction lookahead and the first use of refined history separately (Table~\ref{tab:timing_generalization}). We evaluate Self Forcing and LongLive~\cite{yang2026longlive} on the same 16 MovieGen prompts and LingBot-World-Fast on 24 image-trajectory pairs. Each head selects three historical latents. All variants start from the same reference history and noise.

Predicting 12 layers ahead improves on the previous chunk's ranking in all three models. At one layer ahead, the error is within 0.0024 of using the actual query.

With lookahead fixed at one layer, we switch from prefetching to the refined selection at step $s$. We measure the retained gain as $(E_{\rm pre}-E_s)/(E_{\rm pre}-E_0)$, where $E_{\rm pre}$ and $E_s$ denote errors with prefetching alone and with refinement from step $s$, respectively. Step~1 retains 57--92\% of the gain, but step~3 retains only 9--20\%. The largest drop between steps~1 and~2 occurs on LingBot-World-Fast, where the retained gain falls from 92\% to 31\%. This favors using each layer's refined history as soon as it arrives.
\section{Conclusion and Limitations}
\label{sec:conclusion}
\method{} enables long-horizon robotic world modeling through multi-timescale prediction and deadline-aware KV offloading. It prefetches history across chunks, refines each layer's selection using its own conditioning, and reuses that selection across denoising steps so late transfers can still benefit generation.
Compared with long-window inference on 34\,s DROID rollouts, \method{} reduces per-chunk latency by 47\% and improves prediction quality in the final 17\,s. It cuts GPU KV storage by 53\% across the tested query-aware selectors and reduces LingBot-VA's history KV by 64\% with similar closed-loop success on RoboTwin~2.0.

\paragraph{Limitations}
The host archive grows with the rollout, reaching 148\,GB for 120 LingBot latents. Longer rollouts may require another storage tier~\cite{liu2026worldpager}. On devices with unified memory, the main benefit is a smaller attention context.
Rapid camera turns can make prefetched selections stale, and a grasp or release can change which observations matter across denoising steps.
How well retrieval preserves decisions that depend on a specific early observation remains an open question.

\clearpage
\bibliographystyle{IEEEtran}
\bibliography{references}

\clearpage
\appendices

\section{Transfer Granularity}
\label{sec:supp_transfer}

We measure the copy path on an H100 using pinned host memory in the runtime's KV layout.
Each measurement transfers approximately 200\,MB of randomly chosen units, and we report the median of five repetitions using GPU event timing.
Table~\ref{tab:supp_copy_units} compares separate two-dimensional copies with batched asynchronous copies.
Payload sizes refer to one tensor, with keys and values transferred separately.

\begin{table}[h]
    \caption{Copy throughput in GB/s for different transfer units.
    A per-head latent approaches the throughput of transferring a latent jointly across all heads while preserving independent selection per head.}
    \label{tab:supp_copy_units}
    \centering
    \small
    \begin{tabular}{lrrr}
        \toprule
        Unit & KiB & Separate & Batched \\
        \midrule
        One spatial row & 5 & 2.1 & 2.8 \\
        Nine rows & 45 & 11.9 & 20.8 \\
        Fifteen rows & 75 & 15.5 & 23.2 \\
        One latent, one head & 225 & 21.9 & 25.8 \\
        One latent, all 12 heads & 2700 & 26.8 & --- \\
        \bottomrule
    \end{tabular}
\end{table}

Small row transfers are limited by issue overhead even when batched.
A per-head latent reaches 25.8\,GB/s, close to the 26.8\,GB/s achieved by the much larger shared-latent copy.
This motivates selecting and transferring per-head latents as the smallest measured unit that approaches link saturation in this setting.
The unit contains all spatial tokens of a latent for one head, with both its keys and values included in the working-set budget.

\section{Execution Details}
\label{sec:supp_execution}

\paragraph{Mean-key scoring}
For each layer and head, let $J_r$ be the spatial tokens in row $r$ of a historical latent, and let $I_i$ index the rows of latent $i$. We cache $\bar{\mathbf k}_r=|J_r|^{-1}\sum_{j\in J_r}\mathbf k_j$ when the chunk is committed. For sampled query positions $Q_{\rm samp}$ at step 0, the score used in Eq.~\eqref{eq:method_score} is
\begin{equation}
  \widehat u_i=\sum_{p\in Q_{\rm samp}}\sum_{r\in I_i}
   \frac{\exp(\widehat{\mathbf q}_p^\top\bar{\mathbf k}_r/\sqrt{d_h})}
        {\sum_{r'\in I_{\rm hist}}
         \exp(\widehat{\mathbf q}_p^\top\bar{\mathbf k}_{r'}/\sqrt{d_h})},
  \label{eq:supp_mean_score}
\end{equation}
where $d_h$ is the head dimension and $I_{\rm hist}$ comprises the non-sink history rows scored in that chunk. We restrict the ranked list to eligible candidates after aggregation. We sample query positions along the flattened token sequence at stride 4 for the 34\,s MiniWorld rollouts, Self Forcing, and LingBot-World-Fast. The MiniWorld selector timings in Table~\ref{tab:plugin} use stride 16. Each selected ID retrieves the original K and V for all tokens of that latent and head.

\paragraph{Model-specific transforms}
The LingBot-World-Fast predictor composes the intervening camera-dependent affine transforms before applying the target block's normalization and modulation. Their coefficients are available from the given camera trajectory. In Wan-based models, the difference between the source and target activations includes intervening text cross-attention updates.

\paragraph{Prediction and transfer timing}
Self Forcing and LingBot-World-Fast issue transfers during step~0 using the preceding layer's input. For MiniWorld on H100, 28.7\% of profiled residual transfers exceed one layer's compute time and 0.1\% exceed two. The nominal transfer window is thus two layers on H100 and one on RTX~6000 Ada. MiniWorld uses the preceding layer's input for prediction on both GPUs. Its batched backend scores saved activations after step~0, so step~1 is the first deadline for refinement. We cap new host copies at 36 head-latent units per layer on the 34\,s rollouts.

\paragraph{Residency and readiness}
The runtime tracks resident IDs and pending copies per head. An update reuses slots after their previous reader finishes. The attention operator uses completion flags or stream events to read valid KV entries. Deferring an update leaves the prepared context available for that step, while an admitted transfer that overruns its estimate can expose a wait.

\section{Additional Retrieval Comparisons}
\label{sec:supp_retrieval}

\paragraph{Shared and per-head prefetching}
Shared prefetching uses a single selection across heads. On 256 MiniWorld clips of 10\,s, \method{} improves first-external-view fidelity to W47 by 1.35\,dB over shared prefetching.
On the 34\,s rollouts, both methods improve PSNR against the recorded first external view over W47 during the final 17\,s. The gains are 0.29\,dB for shared prefetching and 0.26\,dB for \method{}.

\paragraph{Exact reranking}
OmniMem~\cite{zhao2026omnimem} selects history with the actual query at every forward pass. \method{} predicts which entries to keep resident and fetches residual misses before attention. On 60\,s rollouts, the maximum relative $\ell_2$ difference from the released implementation is $2.2\times10^{-11}$ across four prompts.
The released runtime takes 4.88\,s per chunk, an optimized blocking reload with our GPU planner takes 1.13\,s, and \method{} takes 1.19\,s. GPU KV storage falls from 43.3 to 41.6\,GiB with the same 65.1\,GiB host archive.

\paragraph{View-based retrieval}
We compare \method{} with field-of-view overlap and temporal proximity on DreamZero~\cite{ye2026dreamzero} with DROID observations~\cite{khazatsky2024droid} and on static revisits in WorldMem's Minecraft test set~\cite{xiao2025worldmem}.
Within each model, both selectors use the same candidates, recent context, and generation noise.
Across 127 DROID windows from 104 trajectories, the wrist-camera rule and \method{} select the same historical latent in 30.49\% of layer-head choices.
\method{} captures more wrist attention, but the paired wrist PSNR difference is small and uncertain ($+0.067$\,dB, 95\% CI $[-0.008, 0.144]$).
On 12 Minecraft revisits, each candidate pool contains a verified earlier view of the landmark. Both selectors improve on recent context alone, and geometry leads \method{} by 0.34\,dB (95\% CI $[0.07, 0.62]$).

\paragraph{Generation overhead}
For Self Forcing, staging buffers and key summaries add 0.38\,GB over W12. Layer-ahead prediction adds 5.6\% per block over prefetching alone on Self Forcing and 2.7\% per chunk on LingBot, where composing the camera-dependent affine terms accounts for most of the cost.
Across 30\,s and 60\,s Self Forcing rollouts, none of the six VBench-Long dimensions shows a significant decline from the original.


\end{document}